\newif\ifsubmission
\ifdefined\JOURNALLAYOUT
  \submissionfalse
  \documentclass[final,5p,times,twocolumn]{elsarticle}
\else
  \submissiontrue
  \documentclass[preprint,review,12pt]{elsarticle}
\fi

\ifsubmission
  \usepackage{lmodern}
\else
  
\fi
\usepackage{amsmath,amssymb}
\usepackage{graphicx}          
\usepackage{booktabs}
\usepackage{multirow}
\usepackage{xcolor}
\usepackage{subcaption}
\usepackage{lineno}
\usepackage[hidelinks,hypertexnames=false]{hyperref}
\usepackage[nameinlink,capitalise]{cleveref}

\usepackage{array}
\usepackage{makecell}
\usepackage{adjustbox}
\newcolumntype{P}[1]{>{\raggedright\arraybackslash}p{#1}}
\newcommand{\hd}[1]{\makecell[lb]{#1}}   

\newcommand{\tablesetup}{%
  \def\baselinestretch{1}%
  \ifsubmission\scriptsize\setlength{\tabcolsep}{3pt}%
  \else\footnotesize\setlength{\tabcolsep}{4pt}\fi
  \renewcommand{\arraystretch}{1.15}}

\ifsubmission
  \newcommand{\pairwidth}{.98\linewidth}
\else
  \newcommand{\pairwidth}{.79\linewidth}
\fi
\graphicspath{{figures/}}

\ifsubmission\fi

\ifsubmission
  \newcommand{\todo}[1]{\textcolor{red}{[TODO: #1]}}
\else
  \newcommand{\todo}[1]{}
\fi

\journal{Image and Vision Computing}

\begin{document}

\begin{frontmatter}

\title{Feature Transfer Between Glass Reflection Removal and Specular Highlight Removal With and Without Polarization}

\author[inst1]{Naoto Nishida\corref{cor1}}
\ead{nawta@g.ecc.u-tokyo.ac.jp}
\cortext[cor1]{Corresponding author.}

\affiliation[inst1]{organization={The University of Tokyo},
            city={Tokyo},
            country={Japan}}

\begin{abstract}
\ifsubmission\selectfont\fi
Glass reflection removal and specular highlight removal both require separating undesired reflected light from an underlying scene or surface, yet it remains unclear whether representations learned on one task transfer to the other. We evaluate feature reuse in both directions under RGB and polarization inputs. With RGB input at 30,000 updates per task, joint training raised peak signal-to-noise ratio (PSNR) over single-task specialists by 0.81~dB for glass reflection removal and 1.62~dB for highlight removal. When matched at 60,000 total updates per model, however, those gaps narrowed to $-0.15$ and $+0.07$~dB, and joint training with polarization showed no consistent advantage across schedules. To separate representation transfer from joint optimization, we froze pretrained encoders and trained new task routers and restorers on the target task. Relative to a frozen untrained encoder, glass-reflection pretraining with polarization improved highlight-region PSNR by $5.84\pm0.51$~dB across three target seeds (one source seed). Reverse transfer improved full-image glass PSNR by 2.14~dB across eight test scenes at one seed, and both gains exceeded their RGB counterparts at the common seed. Zeroing the joint model's spatial guidance maps reduced validation PSNR by 1.96~dB on glass and 7.43~dB on highlights, showing that trained restorers rely on encoder maps even when joint training yields little accuracy gain.

\end{abstract}

\begin{graphicalabstract}
\includegraphics[width=\textwidth]{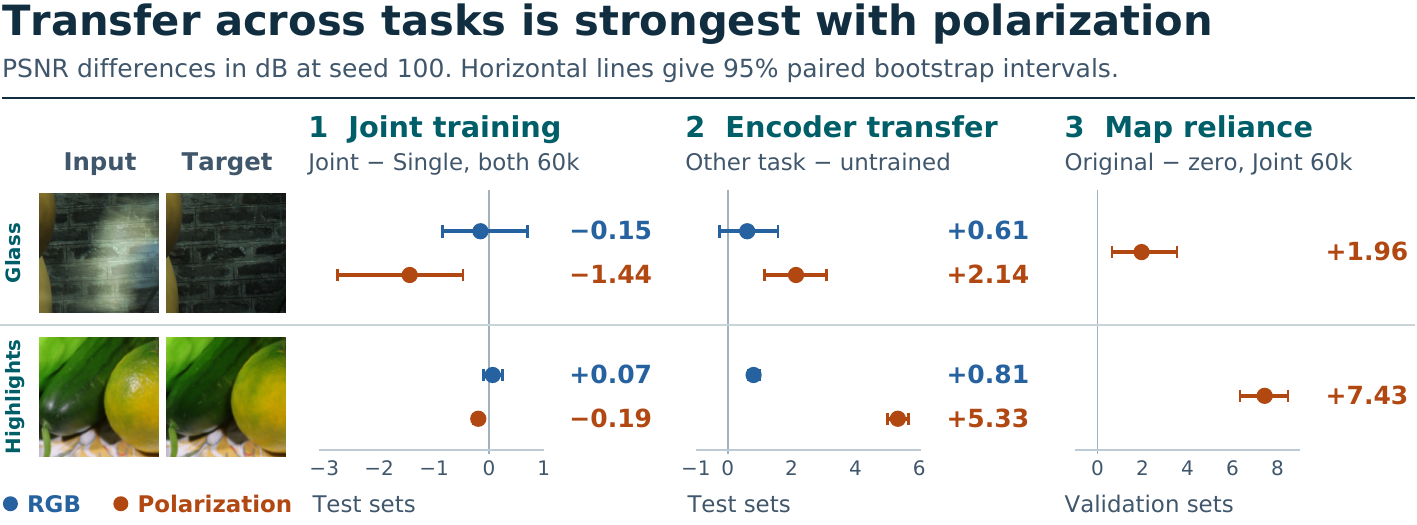}\par
\ifsubmission\else\vfill\fi
\end{graphicalabstract}

\ifsubmission
\begin{highlights}
\item Matching total updates reduces RGB joint-training gaps to 0.15 and 0.07 dB
\item Frozen polarization encoders transfer across reflection and highlight tasks
\item Glass pretraining raises highlight PSNR by 5.84 dB across three target seeds
\item Polarization transfer outperforms RGB transfer in both directions at seed 100
\item Both joint and single-task restorers rely heavily on encoder guidance maps
\end{highlights}

\fi


\end{frontmatter}
\ifsubmission\clearpage\fi

\section{Introduction}
\label{sec:introduction}

Glass reflection removal and specular highlight removal address closely related optical degradations. When a scene is photographed through glass, light reflected off the pane superposes on the transmitted scene; on glossy surfaces, direct specular reflection obscures the underlying diffuse color and texture. The first problem seeks to recover the transmitted layer, whereas the second aims to restore surface appearance under suppressed specularity \cite{wan2017benchmarking,zhang2018perceptual,artusi2011survey,wu2022specularitynet}. In both settings, a restoration network must distinguish surface or scene structure to preserve from reflected light to suppress.

From a single RGB image, this separation is often ambiguous because a bright region may correspond to a white diffuse surface, a specular highlight, or a reflected scene. Measuring intensity across multiple polarizer orientations provides an additional physical cue in both problems \cite{wolff1989using,nayar1997separation,schechner2000polarization,lei2020polarized}. Training a network on either task may therefore encourage sensitivity to polarization modulation at reflection-affected pixels, alongside more generic image features such as edges and local color relationships.

A straightforward way to test whether these tasks benefit from shared representations is to train a single multi-task network and compare it with independent single-task specialists. Joint optimization, however, conflates feature sharing with several confounding factors: each specialist may already learn the relevant cues on its own, the two tasks can compete within shared decoding layers \cite{standley2020which,yu2020gradient}, and holding per-task exposure fixed doubles the total number of optimizer updates relative to a single-task baseline. Consequently, a small difference in joint-training accuracy does not resolve whether an encoder trained solely on one task carries features useful for the other.

In this study, we examine cross-task feature reuse on PolaRGB (glass reflection removal) and PSD (specular highlight removal). Across all comparisons, the restoration backbone receives the same RGB input image while the encoder input switches between RGB and polarization measurements. Our empirical evaluation is organized into three parts. First, we compare fully shared and encoder-shared joint models against single-task specialists under two budget-matching conventions (equal updates per task and equal total updates per model) and show that the apparent RGB advantage of joint training largely disappears once total updates are matched. Second, we isolate representation reuse by freezing pretrained encoders and training new task routers and restorers from scratch, benchmarked against both an untrained frozen encoder and a same-task pretrained encoder; with polarization input, cross-task transfer improves accuracy in both directions. Third, we probe the spatial guidance maps passed from the encoder to the restorer through inference-time interventions and error-localization tests, assessing both when predictions begin to depend on these maps and how closely the maps align with regions of large input error.

The first experiment includes a pre-registered family of comparisons, which we distinguish throughout from subsequent schedule extensions, the frozen-encoder transfer study, and the exploratory guidance analyses. Across these experiments, the clearest evidence of feature reuse appears in glass-to-highlight transfer with polarization, where the improvement holds across three target training seeds.

\section{Related work}
\label{sec:related_work}

\subsection{Glass reflection removal}
Images captured through glass are mixtures of a transmitted scene and a reflected layer. Single-image RGB approaches rely on appearance priors, structural cues, and learned separation networks to recover the transmitted scene \cite{wan2017benchmarking,zhang2018perceptual,li2020cascaded,hu2023dsrnet}. Capturing additional views through a rotating polarizer imposes stronger physical constraints on the two layers \cite{farid1999separating,schechner2000polarization,kong2014physically,wieschollek2018separating,lei2020polarized,lyu2023physics}. In this work, we use the PolaRGB dataset and adapt the transformer restoration backbone of PolarFree \cite{yao2025polarfree}, treating glass reflection removal both as a restoration benchmark and as a pretraining source for specular highlight removal.

\subsection{Specular highlight removal}
Specular highlight removal draws on the dichromatic distinction between surface (specular) and body (diffuse) reflection \cite{shafer1985using,tan2005separating,artusi2011survey}. Deep networks combine contextual image features with auxiliary predictions to estimate the underlying diffuse surface \cite{fu2021multitask,wu2022specularitynet}, while polarization measurements provide complementary cues for separating specular and diffuse components \cite{wolff1989using,nayar1997separation,wen2021polarization}. Unlike PolaRGB, which rotates a camera-side analyzer, the PSD dataset rotates the illumination polarizer with a fixed camera and analyzer \cite{wu2022specularitynet}. Evaluating transfer between PolaRGB and PSD therefore tests generalization across both restoration targets and physical acquisition setups.

\subsection{Multi-task learning and representation transfer}
Multi-task learning investigates which tasks benefit from joint optimization and which layers should be shared \cite{ruder2017overview,vandenhende2022multitask,zhang2022survey,standley2020which,fifty2021efficiently}, and all-in-one image restoration models similarly apply a single backbone to multiple degradations \cite{li2022allinone,potlapalli2023promptir}. Complementing joint training, transferability benchmarks such as Taskonomy evaluate representations by measuring how effectively a frozen or pretrained model supports a new target task \cite{zamir2018taskonomy}. Applying both paradigms to the same task pair separates joint adaptation from one-way feature reuse: joint training lets the encoder adjust to both objectives simultaneously, whereas frozen-encoder transfer measures what a new target restorer can extract from fixed source representations. Holding the RGB restoration path constant across conditions further isolates how polarization input to the encoder alters transfer performance.

\subsection{Analysis of learned guidance maps}
Intermediate spatial maps in restoration networks can strongly influence output pixels without functioning as explicit segmentation masks. In our architecture, the region maps are supervised indirectly through image-level reconstruction losses and mild regularization rather than ground-truth masks, so their names reflect intended rather than enforced roles. Accordingly, we evaluate the learned maps along two distinct axes: first, by intervening on the maps at inference time to measure how strongly the trained restorer depends on them, and second, by testing whether they add predictive value beyond raw optical measurements when locating pixels with large input errors.

\section{Datasets, input representation, and restoration model}
\label{sec:method}

\subsection{Datasets and evaluation splits}
\label{sec:4_1}

\paragraph{Glass reflection removal}
The PolaRGB dataset \cite{yao2025polarfree} pairs an RGB photograph captured through glass with four polarization images taken at analyzer angles of $0^\circ$, $45^\circ$, $90^\circ$, and $135^\circ$, together with a reflection-free reference of the transmitted scene. Because multiple scene folders can share the same reference image, we constructed the validation split by holding out 10\% of the training reference groups so that all folders sharing a reference remained in the same partition. This split yielded 5,690 training inputs across 92 folders (53 references) and 622 validation inputs across 11 folders (six references). For testing, we used the official test set of 188 images spanning eight scenes.

\paragraph{Specular highlight removal}
The PSD dataset \cite{wu2022specularitynet} captures 12 aligned frames per group as the illumination polarizer rotates in $30^\circ$ increments while the camera and its analyzer stay fixed. Its target is the highlight-suppressed frame at $0^\circ$, which serves as a proxy for diffuse surface appearance. Because linear polarization repeats every $180^\circ$, both the $0^\circ$ target frame and its $180^\circ$ counterpart were excluded from all model inputs. We used 642 aligned training groups, 40 validation groups, and 206 aligned test groups, of which 200 met the highlight-mask area threshold used for primary evaluation.

\subsection{Encoder input representation}
\label{sec:4_2}

Across all experiments, the restoration network receives the same RGB image $x$, whereas the encoder receives either $x$ alone (RGB condition) or $x$ concatenated with 13 polarization-derived channels (polarization condition). On PolaRGB, $x$ is the provided RGB capture and the four angle images are given directly. On PSD, we fit the sinusoidal intensity model
\[
 I(\theta)=a+b\cos(2\theta)+c\sin(2\theta)
\]
per pixel and color channel via least squares to input frames 2--6 and 8--12, evaluate the fit at $0^\circ$, $45^\circ$, $90^\circ$, and $135^\circ$, and clip the values to $[0,1]$. The clipped constant term $a$ serves as $x$, meaning that even the RGB baseline on PSD aggregates ten exposures. Although both datasets are mapped into an identical channel layout, they arise from distinct physical capture protocols.

From the four angle images, we form the Stokes quantities $Q=I_0-I_{90}$, $U=I_{45}-I_{135}$, and $S_0=(I_0+I_{45}+I_{90}+I_{135})/2$. Six of the 13 extra channels consist of the four grayscale angle images, the angle of linear polarization $\frac12\operatorname{atan2}(U,Q)$, and the degree of linear polarization $\sqrt{Q^2+U^2}/S_0$. For the remaining seven channels, we compute the per-channel modulation amplitude $A=\sqrt{Q^2+U^2}/2$ and a diffuse proxy $B=\max(S_0-A,0)$, concatenating the three channels of $B$, their chromaticities $B_c/(\sum_j B_j+10^{-6})$, and the channel-averaged amplitude $A$. This representation follows the implemented feature transform; a separate physical minimum baseline is evaluated for reference in \cref{sec:5_reference}.

\subsection{Restoration architecture}
\label{sec:3_2}

\paragraph{Encoder and map head}
The encoder rearranges each $4\times4$ spatial block into channels, projects to 64 channels, and processes the features through six residual convolution blocks. From these features, a token head pools onto a $4\times4$ grid to produce 16 tokens of dimension 256, while a map head upsamples back to the input resolution to predict three spatial maps: two sigmoid outputs ($m_s$ and $m_r$) intended to represent highlights and glass reflections, and a nonnegative uncertainty estimate $u$. Both tasks consume all three maps. Including the 0.296M parameters of the map head, the encoder totals 0.973M parameters with polarization input and 0.854M with RGB input, differing solely in its input convolution.

\paragraph{Router and restorer}
A task router (0.264M parameters) conditions each encoder token on the full token set and a learned embedding of the task indicator (0 for PSD, 1 for PolaRGB) using a normalized multilayer perceptron that outputs a residual token update; its final layer is zero-initialized so the router starts as an identity mapping.

The restoration backbone is a four-level transformer adapted from Restormer and PolarFree \cite{zamir2022restormer,yao2025polarfree} that predicts an additive correction to $x$. Image features attend to the routed tokens, which are progressively compressed to four tokens and then a single token at deeper stages. Immediately after the initial image embedding, a zero-initialized $3\times3$ convolution injects features extracted from $m_s$, $m_r$, $u$, and a constant task-indicator channel. The restorer contains 18.857M parameters (7.079M in the decoder). Because all polarization information reaches the restorer exclusively through the tokens and spatial maps, either pathway can be intervened upon while the other is held fixed.

\subsection{Training objectives}
\label{sec:3_4}

Given an input capture and target RGB image $y$, the shared image loss sums an $\ell_1$ reconstruction term (weight 1), a VGG-19 perceptual loss (0.02), grayscale Fourier phase MSE (0.1), and output total variation (0.0005). A residual-consistency term (0.1) penalizes the $\ell_1$ discrepancy between the predicted and ground-truth removed layers, $x-\hat y$ and $x-y$ (which adds further weight to image reconstruction given the shared input $x$), while a multiscale exclusion loss (0.01) penalizes coincident edges between the restored image and the removed component. On PSD, an additional $\ell_1$ penalty (0.01) regularizes the magnitude of the removed component.

\paragraph{Spatial guidance maps}
Neither $m_s$ nor $m_r$ receives direct mask supervision; instead, both are trained via image-loss gradients flowing back through the restorer, together with a smoothness penalty $0.001[\mathrm{TV}(m_s)+\mathrm{TV}(m_r)]$ and, over the first 5,000 steps, a squared hinge term $0.002\sum_{j\in\{s,r\}}\mathrm{mean}[\max(0,-z_j-12)^2]$ on the pre-sigmoid logits $z_j$ to prevent early saturation near zero. Nothing in this objective enforces physical specialization between $m_s$ and $m_r$, and all evaluation masks remain strictly separate from training supervision.

\paragraph{Uncertainty estimation}
Defining the per-pixel mean absolute RGB error $e_p=\frac13\sum_{c=1}^3|\hat y_{pc}-y_{pc}|$, we supervise $u$ with the pixelwise Gaussian negative log-likelihood
\begin{equation}
\ell_u(p)=\frac12\left[\frac{e_p^2}{u_p^2+\epsilon}+
               \log(u_p^2+\epsilon)\right],\quad \epsilon=10^{-6}.
\label{eq:nll}
\end{equation}
Here the first term penalizes underestimating $u_p$ where reconstruction error is large, while the logarithmic term prevents $u_p$ from growing arbitrarily; for a fixed $e_p$, the loss is minimized at $u_p^2=\max(e_p^2-\epsilon,0)$. Because the network jointly optimizes $\hat y$ and $u$ while feeding $u$ back into the restorer, \cref{eq:nll} acts as a self-supervised error signal without external uncertainty annotations. Its weight ramps linearly to 0.05 over the first 3,000 steps, matching the warmup schedule used for the residual-consistency and exclusion terms.

\subsection{Optimization and evaluation metrics}
\label{sec:4_3}

Each training batch consists of four random $256\times256$ crops drawn from a single task. Geometric augmentations transform the polarization channels consistently: spatial flips negate the angle of linear polarization, and $90^\circ$ rotations shift it by $90^\circ$ alongside the corresponding permutation of the four angle images. Models are trained with AdamW ($(\beta_1,\beta_2)=(0.9,0.999)$, weight decay $10^{-4}$), cosine learning-rate decay from $10^{-4}$ to $10^{-6}$ over the full run, and per-module gradient-norm clipping at 0.01 on NVIDIA GeForce RTX 5090 GPUs. Unless stated otherwise, reported test metrics use the final checkpoint of each schedule.

Predictions are clipped to $[0,1]$, and peak signal-to-noise ratio (PSNR) is computed as $10\log_{10}(1/\mathrm{MSE})$, capped at 100~dB. On PolaRGB, full-image PSNR is first averaged within each scene and then averaged equally across scenes so that scenes with more frames do not dominate the mean. On PSD, because highlight suppression affects only a fraction of pixels, primary PSNR is evaluated inside a mask where the grayscale range across the ten input frames exceeds 0.10; requiring at least 50 mask pixels excludes six test groups, and the remaining 200 group scores are weighted equally.

In addition to primary PSNR, we report full-image structural similarity (SSIM) and learned perceptual image patch similarity (LPIPS, AlexNet backbone), as well as secondary PSNR computed over the entire image on PSD and over pixels with an absolute grayscale input--reference difference above 0.05 on PolaRGB (used strictly at evaluation). Paired contrasts are formed on identical test units (scenes or groups), and unless noted otherwise, confidence intervals are 95\% percentile intervals from 10,000 paired bootstrap resamples of those units.

\section{Experiment 1: Joint versus single-task training}
\label{sec:experimental_setup}
\label{sec:results}

\subsection{Parameter sharing and training budgets}
\label{sec:3_3}

We first compare single-task specialists against shared multi-task architectures trained from random initialization (\cref{tab:arms}). Under the \emph{Single} configuration, each task receives its own independent encoder, router, and restoration transformer. Under \emph{Joint}, a single network serves both tasks, with the task indicator selecting the desired output. For polarization input, we also include a \emph{Shared encoder} arm that shares only the encoder while retaining task-specific routers and restorers, testing a more restricted form of parameter sharing.

\begin{table*}[tbp]
\centering
\caption{Model configurations in Experiment 1. Component counts (encoders / routers / restorers) and total stored parameters (in millions) reflect the models needed to serve both tasks. Each schedule lists the total updates of a single training run (applied separately to each specialist under Single), with exploratory extensions shown in the final column.}
\label{tab:arms}
\tablesetup
\begin{tabular}{@{}llcrrr@{}}
\toprule
Training & Input & \hd{Encoders / routers /\\restorers} & \hd{Stored\\parameters} & \hd{Main\\schedule} & \hd{Longer\\schedule} \\
\midrule
Single & RGB & 2 / 2 / 2 & 39.950 & 30k & 60k\\
Joint & RGB & 1 / 1 / 1 & 19.975 & 60k & --\\
\addlinespace
Single & Polarization & 2 / 2 / 2 & 40.190 & 30k & 60k\\
Joint & Polarization & 1 / 1 / 1 & 20.095 & 60k & 120k\\
Shared encoder & Polarization & 1 / 2 / 2 & 39.217 & 60k & --\\
\bottomrule
\end{tabular}
\end{table*}

Shared models alternate batches from PSD and PolaRGB, beginning each epoch with a PSD batch and reshuffling each dataset independently upon exhaustion. A 60k-step joint run therefore allocates roughly 30k updates to each task despite the different dataset sizes. Comparing Joint (60k) against Single (30k) matches per-task updates, though Joint still executes twice as many total optimizer steps along a longer cosine decay. Conversely, comparing Joint (60k) against Single (60k) matches total updates per run, giving the specialist twice as many target-task batches. Examining both baselines separates the benefit of cross-task batches from the effect of extra optimization steps.

\subsection{Pre-registered contrasts and schedule extensions}
\label{sec:4_4}
\label{sec:4_6}
\label{sec:4_7}

Following established guidance on pre-registration and empirical reporting \cite{nosek2018preregistration,bertinetto2021preface,hofman2023preregistration,pineau2021improving,bouthillier2021accounting,agarwal2021deep}, we distinguish pre-specified analyses from exploratory follow-ups. The primary design, metrics, and statistical tests were registered on 24 October 2026 prior to training the main models, although earlier codebase development had accessed both test sets. Nine dated amendments modified the initial plan: polarization was retained as an input factor despite a pilot rule that would have chosen RGB on PSD; compute constraints reduced the primary plan from three seeds to one before any comparison among main models; transfer experiments were deferred; and auxiliary polarization supervision was omitted.

At 30k updates per task, four paired contrasts were defined per task: C1 compares Joint against Single with polarization; C2 compares Shared encoder against Single with polarization; C3 measures the Single-task shift from RGB to polarization; and C4 tests the modality interaction by subtracting the RGB Joint-minus-Single gap from the polarized one (with the standalone RGB Joint-minus-Single contrast reported as an exploratory decomposition of C4). Evaluating these four contrasts across two tasks yields a registered family of eight two-sided Wilcoxon signed-rank tests (SciPy 1.15.3 defaults) with Holm correction at $\alpha=0.05$. Note that with eight PolaRGB test scenes, the minimum attainable exact two-sided $p$-value is $2/2^8$, which exceeds the first two Holm thresholds.

For C1 and C2, the pre-registered criterion for beneficial sharing required a mean gain of at least 0.3~dB on one task with a positive 95\% confidence interval lower bound and a lower bound above $-0.2$~dB on the other, while an effect whose entire 95\% interval lies within $\pm0.3$~dB is classified as bounded. This magnitude threshold complements the signed-rank test, which assesses shifts in the distribution of paired differences. For C3 and C4, we report point estimates, intervals, and adjusted $p$-values without magnitude labels, a choice fixed alongside $\alpha$ after validation and prior to main test evaluation.

\paragraph{Schedule extensions}
\label{sec:4_5}
Because both polarized Single models gained more than 0.2~dB on validation between 20k and 30k updates, we trained separate 60k-step Single runs with full 60k cosine schedules. Only glass reflection removal met the extension criterion (over 0.2~dB gain with a positive interval lower bound at the new endpoint), so Single 30k was retained for the registered contrasts as planned, while polarized Single 60k comparisons were added exploratorily before main test evaluation on 3 November 2026. The RGB Single 60k and polarized Joint 120k runs were added after inspecting the initial test results. Because every schedule has its own cosine horizon, comparisons against 30k endpoints cannot isolate convergence speed, and all extended-schedule contrasts are reported outside the registered testing family.

\subsection{Joint versus single-task accuracy}
\label{sec:5_main}

\begin{table*}[tbp]
\centering
\caption{Test-set contrasts for Experiment 1. Main comparisons match per-task updates at 30k, whereas the lower blocks report exploratory schedules. Values are mean paired PSNR differences in dB with 95\% bootstrap intervals across eight PolaRGB scene means (glass, full image) and 200 PSD groups (highlights, masked); positive values favor the first model. Holm-adjusted $p$-values apply exclusively to the eight registered tests.}
\label{tab:primary_contrasts}
\tablesetup
\begin{adjustbox}{max width=\linewidth}
\begin{tabular}{@{}llrrr rrr@{}}
\toprule
& & \multicolumn{3}{c}{Glass, full image} & \multicolumn{3}{c}{Highlights, masked}\\
\cmidrule(lr){3-5}\cmidrule(l){6-8}
Comparison & Input & Mean & 95\% interval & Holm $p$ & Mean & 95\% interval & Holm $p$\\
\midrule
\multicolumn{8}{@{}l}{\emph{Joint 60k and Single 30k, matched updates per task}}\\
Joint $-$ Single & RGB & $+0.810$ & $[0.144,1.584]$ & -- & $+1.615$ & $[1.438,1.800]$ & -- \\
C1. Joint $-$ Single & Pol. & $-0.164$ & $[-0.323,0.014]$ & .219 & $-0.178$ & $[-0.256,-0.103]$ & $<.001$ \\
C2. Shared encoder $-$ Single & Pol. & $-0.211$ & $[-0.796,0.472]$ & .641 & $-0.059$ & $[-0.121,0.003]$ & .031 \\
C3. Single, pol.\ $-$ RGB & Both & $+2.740$ & $[1.482,4.145]$ & .031 & $+5.418$ & $[5.084,5.747]$ & $<.001$ \\
C4. Joint effect, pol.\ $-$ RGB & Both & $-0.974$ & $[-1.772,-0.252]$ & .164 & $-1.793$ & $[-2.005,-1.592]$ & $<.001$ \\
\midrule
\multicolumn{8}{@{}l}{\emph{Joint 60k and Single 60k, matched total updates per model}}\\
Joint $-$ Single & RGB & $-0.154$ & $[-0.850,0.705]$ & -- & $+0.070$ & $[-0.102,0.245]$ & --\\
Joint $-$ Single & Pol. & $-1.443$ & $[-2.757,-0.474]$ & -- & $-0.193$ & $[-0.285,-0.104]$ & --\\
Shared encoder $-$ Single & Pol. & $-1.490$ & $[-2.241,-0.853]$ & -- & $-0.074$ & $[-0.164,0.015]$ & --\\
\midrule
\multicolumn{8}{@{}l}{\emph{Joint 120k and Single 60k, matched updates per task at twice the original budget}}\\
Joint $-$ Single & Pol. & $-0.703$ & $[-1.761,0.232]$ & -- & $+0.337$ & $[0.192,0.490]$ & --\\
\bottomrule
\end{tabular}
\end{adjustbox}
\end{table*}

\paragraph{Matched updates per task}
At 30k updates per task, the RGB Joint model outperformed the RGB specialist in five of eight glass scenes and 188 of 200 highlight groups, yielding mean gains of 0.81 and 1.62~dB, respectively (\cref{tab:primary_contrasts}). Under polarization input, however, those differences reversed to $-0.16$ and $-0.18$~dB, and sharing only the encoder likewise led to small mean decreases. Neither sharing configuration met the registered criterion for improvement. On highlights, both C1 and C2 remained within the $\pm0.3$~dB magnitude bounds even though the signed-rank tests detected reliable shifts; on glass, both confidence intervals extended below $-0.3$~dB, precluding an equivalence conclusion.

\paragraph{Effect of polarization input}
Adding polarization to the single-task encoder (C3) improved accuracy in all eight glass scenes and 197 of 200 highlight groups. On PSD, this gain was concentrated in specular regions, where a 5.42~dB rise inside the highlight mask translated into 0.87~dB across the full image. The modality interaction on the joint-training effect (C4) was $-1.79$~dB for highlights and $-0.97$~dB for glass; the highlight interaction remained statistically significant after Holm adjustment across the eight tests, whereas on glass the bootstrap interval excluded zero while the adjusted rank test remained inconclusive.

\paragraph{Matched total updates}
\label{sec:5_training}
Extending the RGB specialist from 30k to 60k updates increased glass PSNR from 18.93 to 19.89~dB and highlight PSNR from 20.51 to 22.05~dB, narrowing the Joint-minus-Single differences to $+0.07$~dB on highlights and $-0.15$~dB on glass, with both intervals spanning zero. For polarization input, the 60k Single schedule produced a notable 1.28~dB improvement on glass over Single 30k (driven largely by a single scene), putting Joint 60k behind by 1.44~dB. The RGB joint-training advantage observed at 30k per task therefore hinges on how training budgets are matched.

\begin{figure*}[tbp]
\centering
\includegraphics[width=.94\linewidth]{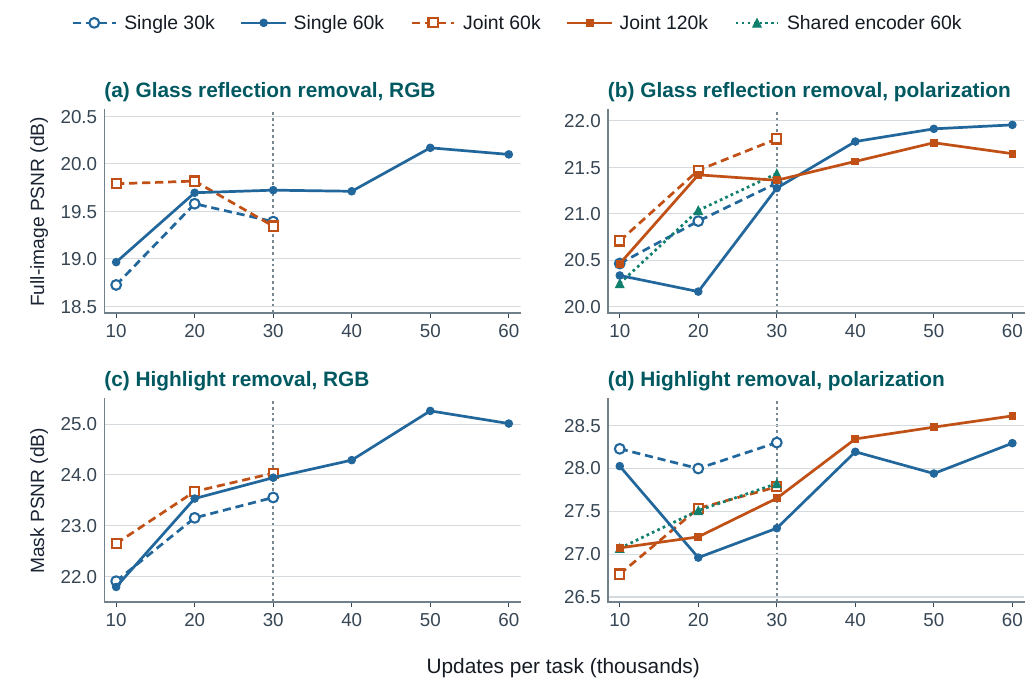}
\caption{Primary validation PSNR across saved checkpoints as a function of per-task updates, averaged over 11 PolaRGB validation folders (left) and 40 PSD validation groups (right). Because joint runs alternate batches, each point corresponds to roughly twice as many total optimizer steps as shown on the horizontal axis; legend labels give total run schedules, vertical lines mark 30k per-task updates, and vertical axes are scaled per panel.}
\label{fig:checkpoint_validation}
\end{figure*}

\paragraph{Doubled per-task budget}
Training the polarized Joint model for 120k total updates matched polarized Single 60k at roughly 60k updates per task (\cref{fig:checkpoint_validation}). Under this schedule, Joint gained 0.34~dB on highlights (improving 126 of 200 groups) while trailing Single on glass by 0.70~dB (improving three of eight scenes, with a wide interval crossing zero). Although the sign of the highlight contrast shifted at the longer schedule, no evaluated budget yielded a consistent joint-training gain across both tasks.

\begin{table*}[tbp]
\centering
\caption{Absolute test-set performance in Experiment 1. Primary PSNR (dB) is evaluated over the full image for glass (PolaRGB) and inside the highlight mask for PSD; additional PSNR uses a reference-derived reflection mask for glass and the full image for PSD. SSIM and LPIPS are computed on full images (lower LPIPS is better). The bottom four rows in each panel serve as external reference points and do not enter model contrasts.}
\label{tab:absolute}
\tablesetup
\begin{adjustbox}{max width=\linewidth}
\begin{tabular}{@{}llrrrrrr@{}}
\toprule
Method & Input & \hd{Total\\steps} & \hd{Primary\\mean} & \hd{Primary\\median} & \hd{Additional\\PSNR} & SSIM & LPIPS \\
\midrule
\multicolumn{8}{@{}l}{\emph{Glass reflection removal (PolaRGB)}}\\
Single & RGB & 30k & 18.926 & 19.380 & 16.395 & .812 & .187\\
Single & RGB & 60k & 19.890 & 21.146 & 17.882 & .821 & .181\\
Joint & RGB & 60k & 19.736 & 20.638 & 17.579 & .826 & .185\\
\addlinespace
Single & Polarization & 30k & 21.667 & 22.442 & 18.803 & .850 & .164\\
Single & Polarization & 60k & 22.945 & 22.659 & 20.744 & .860 & .156\\
Joint & Polarization & 60k & 21.503 & 22.343 & 18.698 & .850 & .162\\
Joint & Polarization & 120k & 22.242 & 22.540 & 19.915 & .850 & .163\\
Shared encoder & Polarization & 60k & 21.456 & 21.671 & 18.428 & .849 & .166\\
\cmidrule{1-8}
Input & RGB & -- & 17.235 & 17.497 & 13.305 & .819 & .179\\
Malus minimum & Four angles & -- & 19.701 & 18.708 & 16.105 & .838 & .154\\
DSRNet & RGB & -- & 19.272 & 18.690 & 16.999 & .847 & .154\\
DSRNet (+200 pairs) & RGB & -- & 18.898 & 19.046 & 15.638 & .846 & .157\\
\midrule
\multicolumn{8}{@{}l}{\emph{Specular highlight removal (PSD)}}\\
Single & RGB & 30k & 20.505 & 20.477 & 29.788 & .957 & .026\\
Single & RGB & 60k & 22.050 & 22.381 & 30.130 & .958 & .025\\
Joint & RGB & 60k & 22.120 & 22.497 & 29.894 & .957 & .026\\
\addlinespace
Single & Polarization & 30k & 25.923 & 26.608 & 30.656 & .963 & .026\\
Single & Polarization & 60k & 25.939 & 26.661 & 30.430 & .962 & .028\\
Joint & Polarization & 60k & 25.745 & 26.307 & 30.653 & .963 & .027\\
Joint & Polarization & 120k & 26.275 & 26.993 & 30.663 & .963 & .026\\
Shared encoder & Polarization & 60k & 25.864 & 26.732 & 30.524 & .963 & .026\\
\cmidrule{1-8}
Input & Ten-frame mean & -- & 17.206 & 16.804 & 27.554 & .952 & .032\\
Sinusoid fit & Five frames & -- & 24.788 & 24.724 & 30.389 & .964 & .025\\
Sinusoid fit & Ten frames & -- & 24.264 & 24.135 & 30.262 & .963 & .025\\
SpecularityNet & One frame & -- & 18.131 & 18.309 & 27.366 & .937 & .037\\
\bottomrule
\end{tabular}
\end{adjustbox}
\end{table*}

\subsection{Reference baselines, qualitative examples, and parameter count}
\label{sec:5_reference}
\begin{figure*}[tbp]
\centering
\includegraphics[width=\pairwidth,height=.63\textheight,keepaspectratio]{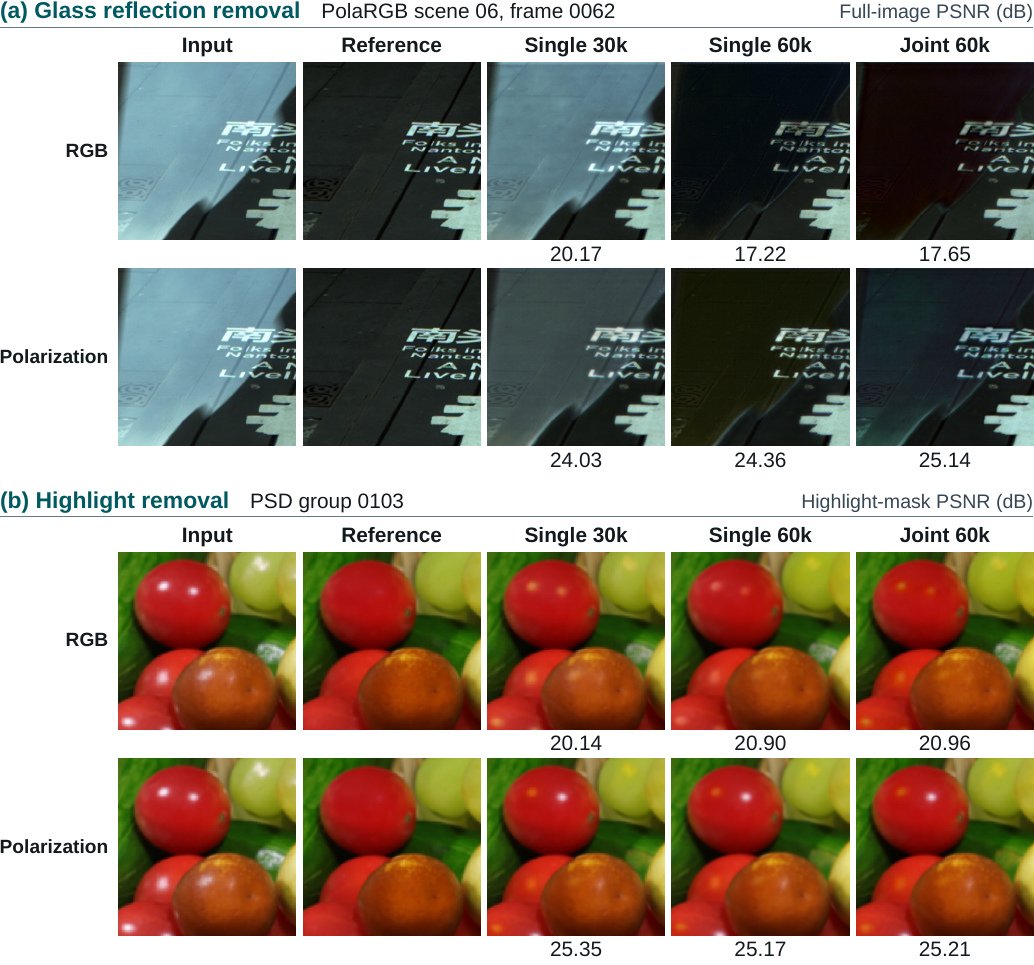}
\caption{Qualitative comparison of joint and single-task restoration on two test examples selected at the 90th percentile (PolaRGB scene 06, frame 0062) and 50th percentile (PSD group 0103) of the polarized Joint 60k minus Single 30k distribution. Crops center on the window with the largest input--reference discrepancy (within the highlight mask for PSD), while reported scores cover the full PolaRGB frame or the entire PSD highlight mask.}
\label{fig:joint_pair}
\end{figure*}

To place these scores in context, \cref{tab:absolute} includes non-learning optical baselines and published RGB models. On PolaRGB, we evaluate the per-channel Malus minimum, $(I_0+I_{90})/2-A$, alongside both official DSRNet-L checkpoints \cite{hu2023dsrnet} (the second trained with 200 extra real pairs), applying reflection padding to multiples of 32 before cropping predictions back to original dimensions. The RGB Joint model exceeded the first DSRNet checkpoint by 0.46~dB in PSNR, though with a higher LPIPS.

On PSD, evaluating the sinusoidal fit from \cref{sec:4_2} at $0^\circ$ already achieved 24.79~dB using frames 2--6 and 24.26~dB using all ten input frames, reflecting the fact that the PSD target is itself a frame from the same polarization sequence. We also retrained SpecularityNet \cite{wu2022specularitynet} with its native loader using frame 4 ($90^\circ$) as single-frame input; because input modalities, training splits, and architectures differ substantially, these entries provide context rather than controlled baselines.

\Cref{fig:joint_pair} illustrates how aggregate metrics relate to visual restoration. On the PSD fruit example, the RGB Joint margin dropped from 0.82 to 0.06~dB once the specialist trained for 60k updates. On the PolaRGB example, RGB Single 30k left a pronounced bright reflection inside the cropped region despite attaining a higher full-frame PSNR than either 60k RGB model, showing that localized reflection suppression does not always dominate whole-frame PSNR.

From a deployment standpoint, the polarized Joint model halves stored parameters relative to two separate specialists (20.095M versus 40.190M), though each forward pass still traverses a full network and therefore implies no reduction in inference latency or peak memory. Because joint optimization allows both tasks to shape all shared layers, these end-to-end scores do not directly measure whether features learned on one task transfer to the other, motivating the frozen-encoder study in \cref{sec:transfer}.

\section{Experiment 2: Frozen-encoder cross-task transfer}
\label{sec:transfer}

\subsection{Transfer protocol}
To isolate feature reuse from joint optimization, we froze the entire encoder (including its map heads) and trained a freshly initialized task router and restoration transformer on the target task for 20,000 updates. Three frozen encoder states were compared: an untrained random encoder (\emph{Init}), an encoder pretrained for 30,000 updates on the opposite task (\emph{Other}), and an encoder pretrained for 30,000 updates on the target task itself (\emph{Self}). Within each combination of target task, input modality, and target training seed, all three arms began from identical router and restorer weights. Transfer benefit is quantified by the mean paired difference
\[
 T=\mathrm{PSNR}_{\mathrm{Other}}-\mathrm{PSNR}_{\mathrm{Init}},
\]
while Self establishes an upper reference for fixed-encoder performance under same-task pretraining.

All four direction-by-input configurations were evaluated at target seed 100. Polarized glass-to-highlight transfer was also replicated at target seeds 101 and 102, giving 18 target runs in total. Parameter checks confirmed that frozen encoder weights remained bitwise identical to their source checkpoints. The router and restorer kept the batch size, crop size, and AdamW setup of Experiment 1 with a cosine schedule decaying from $10^{-4}$. Because the test sets had already been evaluated in Experiment 1 and an initial glass-to-highlight probe, we treat this experiment as a follow-up study with its own family of four Holm-adjusted tests at target seed 100.

\begin{table*}[tbp]
\centering
\caption{Frozen-encoder transfer on the test sets (all scores and differences in dB). The top four rows correspond to target seed 100, and the bottom two rows vary only the target training seed. Scores are averaged over 200 PSD highlight masks or across eight PolaRGB scene means (full image). Intervals reflect 10,000 paired bootstrap resamples of test units, wins count units with $T>0$, and Holm correction covers the four two-sided Wilcoxon signed-rank tests of $T$ at seed 100. Differences are computed from unrounded values.}
\label{tab:transfer}
\tablesetup
\begin{adjustbox}{max width=\linewidth}
\begin{tabular}{@{}llrrrrlrrl@{}}
\toprule
Source $\to$ target & Input & Init & Other & Self & $T$ & 95\% interval & Wins & Holm $p$ & Other $-$ Self [95\% interval]\\
\midrule
PolaRGB $\to$ PSD & Pol. & 19.59 & 24.92 & 25.70 & $+5.33$ & $[5.01,5.66]$ & 196/200 & $<.001$ & $-0.78\ [-0.91,-0.66]$\\
 & RGB & 19.71 & 20.52 & 20.37 & $+0.81$ & $[0.64,0.99]$ & 170/200 & $<.001$ & $+0.16\ [0.01,0.30]$\\
\addlinespace
PSD $\to$ PolaRGB & Pol. & 18.50 & 20.64 & 21.60 & $+2.14$ & $[1.16,3.09]$ & 7/8 & .031 & $-0.96\ [-2.49,0.30]$\\
 & RGB & 18.49 & 19.10 & 19.23 & $+0.61$ & $[-0.26,1.58]$ & 5/8 & .547 & $-0.13\ [-1.06,0.60]$\\
\midrule
\multicolumn{10}{@{}l}{\emph{Additional target seeds for transfer from PolaRGB to PSD with polarization}}\\
Seed 101 & Pol. & 19.35 & 25.18 & 26.01 & $+5.83$ & $[5.47,6.18]$ & 195/200 & -- & $-0.83\ [-0.94,-0.72]$\\
Seed 102 & Pol. & 18.42 & 24.78 & 25.75 & $+6.35$ & $[5.98,6.72]$ & 197/200 & -- & $-0.98\ [-1.10,-0.86]$\\
\bottomrule
\end{tabular}
\end{adjustbox}
\end{table*}

\begin{figure*}[tbp]
\centering
\includegraphics[width=\pairwidth,height=.63\textheight,keepaspectratio]{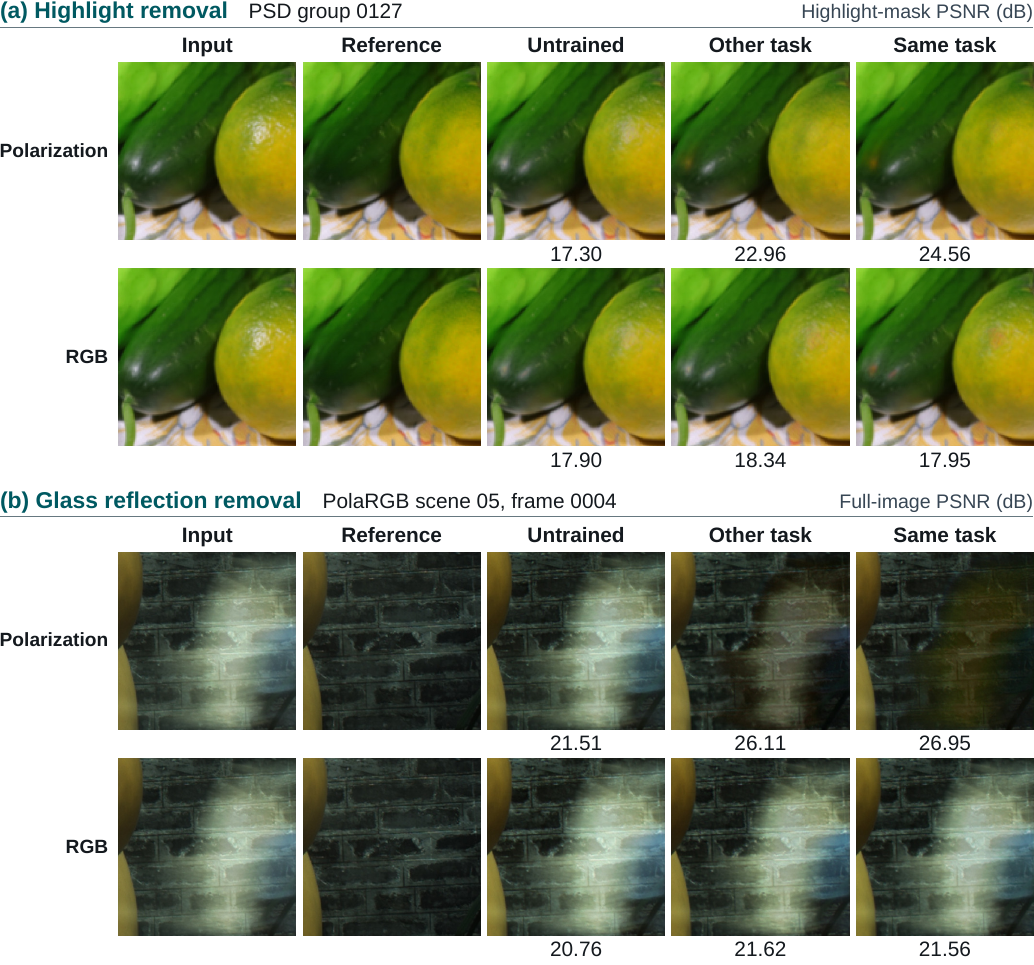}
\caption{Qualitative comparison of frozen-encoder transfer at target seed 100 after 20k updates, showing matched crops under both input modalities. Reported PSNR values cover the full PSD highlight mask or the full PolaRGB frame. PSD group 0127 sits at the median polarized transfer gain across 200 groups, and PolaRGB frame 0004 lies closest to the mean gain in the scene with the largest polarized improvement (scene 05).}
\label{fig:transfer_pair}
\end{figure*}

\subsection{Bidirectional transfer with polarization}
With polarization input, freezing an encoder pretrained on glass reflections improved highlight removal in 196 of 200 test groups at target seed 100 (\cref{tab:transfer}). Holding the source encoder fixed at seed 100, target seeds 100, 101, and 102 yielded highlight-mask gains of 5.33, 5.83, and 6.35~dB, respectively (mean 5.84~dB, sample SD 0.51~dB). Every target seed had a strictly positive 95\% paired bootstrap interval, satisfying the follow-up replication criterion, while full-image PSNR rose by 0.68 to 1.08~dB. On average, Other remained 0.86~dB behind Self within the highlight mask, indicating a residual advantage from target-specific encoder training. Expressed relative to the Self-minus-Init dB gain, Other captured 86.7--87.5\% across the three seeds, though this ratio summarizes PSNR recovery on PSD rather than the proportion of underlying features shared by the two encoders.

In the opposite direction, pretraining on specular highlights improved glass reflection removal by 2.14~dB across the eight test scenes, with gains in seven. The Other-minus-Self gap was $-0.96$~dB (95\% interval $[-2.49,0.30]$), so the small scene count leaves the magnitude and sign of the difference relative to same-task pretraining uncertain. Because reverse transfer and both RGB settings were run only at target seed 100, the intervals in \cref{tab:transfer} reflect variation over test units conditional on those trained models.

\subsection{Comparison with RGB pretraining}
Under RGB input, glass pretraining increased test highlight-mask PSNR by 0.81~dB even though the corresponding validation change was near zero ($-0.01$~dB). RGB transfer to glass was inconclusive ($+0.61$~dB, 95\% interval $[-0.26,1.58]$). Direct paired comparisons on matched test units at seed 100 gave $T_{\mathrm{pol}}-T_{\mathrm{RGB}}=4.52$~dB (95\% interval $[4.20,4.85]$) for highlight removal and $1.53$~dB ($[0.60,2.30]$) for glass reflection removal. Polarization thus produced larger transfer gains in both directions. Still, replacing three RGB channels with 16 polarization-derived channels changes multiple inputs at once, so this contrast alone does not identify which optical cues drive the gain.

\paragraph{Comparison with same-task pretraining}
Across all four conditions at seed 100, mean Other and Self scores stayed within 0.13 to 0.96~dB of each other. With RGB input, Other slightly surpassed Self on highlights ($+0.16$~dB) and trailed by $-0.13$~dB on glass with a wide confidence interval. In the polarized highlight crop of \cref{fig:transfer_pair}, Self outperformed Other by 1.60~dB, whereas the ranking inverted under RGB. On the glass example, polarized cross-task transfer suppressed the bright reflected band and lifted PSNR from 21.51 to 26.11~dB, compared with a 0.86~dB shift under RGB. This scene represents a strong positive case; conversely, on frame 0002 of scene 02, polarized Other scored 0.50~dB below Init. Because each newly trained restorer can learn an arbitrary readout from the frozen encoder outputs, comparable final PSNRs do not imply identical internal representations, prompting a closer look at how restorers use the encoder's spatial maps in \cref{sec:5_maps}.

\section{Experiment 3: Reliance on encoder guidance maps}
\label{sec:5_maps}

\subsection{Guidance-map intervention protocol}
Because the encoder communicates with the restorer through both spatial maps and global tokens, we performed inference-time interventions on the polarized models trained at seed~100. At each saved checkpoint $t$, every validation input was evaluated twice under identical network weights, RGB input, tokens, and task indicator: once with the predicted maps intact and once with all three maps $(m_s,m_r,u)$ zeroed out. Reliance on the spatial maps is quantified by the mean paired PSNR drop,
\[
D(t)=\frac{1}{n}\sum_{i=1}^{n}
 \bigl[P_i^{\mathrm{original}}(t)-P_i^{\mathrm{zero}}(t)\bigr],
\]
where $P_i$ denotes highlight-mask PSNR on PSD ($n=40$ validation groups) or scene-averaged full-image PSNR on PolaRGB ($n=11$ validation scenes). Ninety-five percent intervals are computed from 10,000 paired bootstrap resamples of groups or scenes, noting that the 11 PolaRGB validation folders share six reference images and therefore warrant cautious interpretation.

\begin{figure*}[tbp]
\centering
\includegraphics[width=0.93\linewidth]{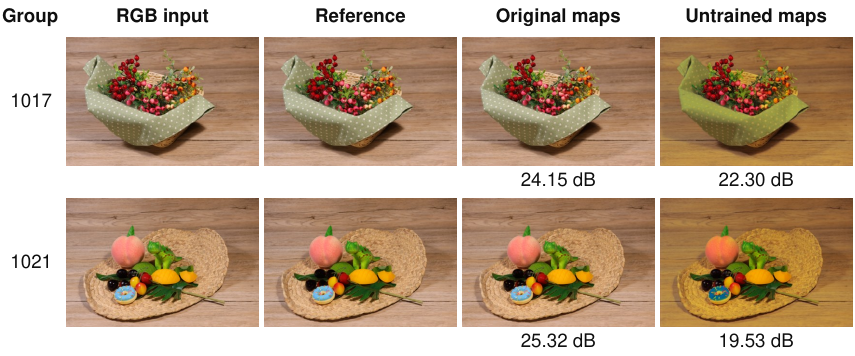}
\caption{Effect of substituting untrained-encoder guidance maps after frozen PolaRGB-to-PSD transfer. The rightmost two columns use identical RGB inputs and routed tokens; replacing the maps introduces a yellow color cast across the scene. Groups 1017 and 1021 correspond to the 10th and 50th percentiles of mask PSNR drop across the 40 validation groups.}
\label{fig:map_swap}
\end{figure*}

\paragraph{Frozen-encoder transfer}
When the glass-pretrained encoder was frozen and adapted to PSD, zeroing the guidance maps lowered validation PSNR by 4.08~dB at 10k target updates and 4.76~dB at 20k. This drop increased in 39 of 40 groups, by 0.68~dB on average (95\% interval $[0.50,0.87]$). At the 20k checkpoint, we also substituted outputs from the untrained Init encoder one pathway at a time. Replacing only the spatial maps dropped mean PSNR from 27.33 to 21.65~dB, and replacing only the tokens dropped it to 21.13~dB, showing that the restorer depended on both pathways. In \cref{fig:map_swap}, substituting untrained maps introduces a global color shift well outside the specular highlights.

\begin{table}[tbp]
\centering
\caption{Mean validation PSNR drop $D(t)$ (dB, with 95\% bootstrap intervals) upon zeroing guidance maps at 10k and 60k total updates. In the 60k joint run, updates are split evenly between the two tasks.}
\label{tab:map_drop}
\tablesetup
\begin{adjustbox}{max width=\linewidth}
\begin{tabular}{@{}llrr@{}}
\toprule
Data & Training & 10k & 60k \\
\midrule
PSD & Joint & 6.87 [6.24, 7.47] & 7.43 [6.33, 8.47] \\
    & Single & 5.05 [4.12, 5.97] & 7.74 [6.84, 8.70] \\
\addlinespace
PolaRGB & Joint & 1.47 [0.57, 2.66] & 1.96 [0.64, 3.54] \\
        & Single & 1.06 [0.08, 2.24] & 3.22 [1.88, 4.55] \\
\bottomrule
\end{tabular}
\end{adjustbox}
\end{table}

\subsection{Reliance across joint and single-task schedules}
In the 60k Joint run, substantial dependence on the spatial maps emerged by the first saved checkpoint (\cref{tab:map_drop}). Across the six checkpoints spaced 10k updates apart, $D(t)$ stayed between 6.87 and 7.52~dB on PSD and between 1.47 and 1.96~dB on PolaRGB; in the separate 120k Joint run, final drops were 7.31 and 1.55~dB, respectively.

At 60k total updates, confidence intervals for Joint and Single overlapped on both tasks, though Single models showed steeper growth in $D(t)$ between 10k and 60k. On PSD, the Single drop rose from 5.05 to 7.74~dB mainly because zero-map PSNR fell from 22.98 to 20.55~dB while intact-map PSNR moved only from 28.02 to 28.29~dB. Because zeroed maps expose the restorer to inputs unseen during training, these drops confirm that trained models actively read the map pathway. They do not show whether guidance maps outperform a map-free architecture, speed up convergence, or separate distinct reflection components.

\subsection{Error-localization analysis}

\begin{figure*}[tbp]
\centering
\includegraphics[width=.97\linewidth]{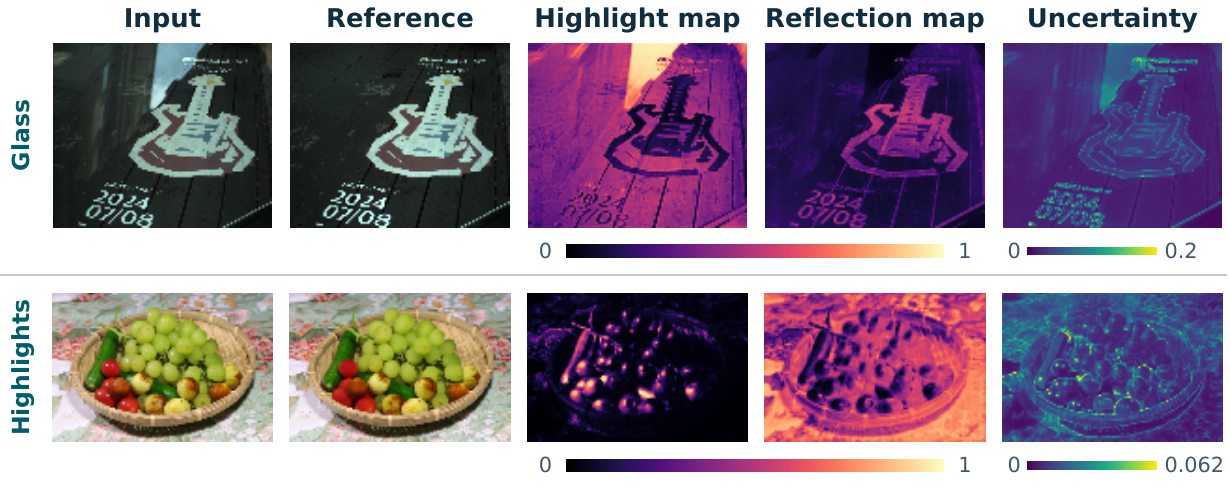}
\caption{Guidance maps predicted by polarized Joint 60k on the two test examples from \cref{fig:joint_pair}. Region maps $m_s$ and $m_r$ are scaled to $[0,1]$, while uncertainty $u$ is clipped at the task-specific 99th percentile (0.2 for glass and 0.062 for highlights); brighter intensities denote larger values.}
\label{fig:maps}
\end{figure*}

In \cref{fig:maps}, $m_s$ activates on small specular spots on the fruit but also responds broadly across the glass scene, whereas $m_r$ highlights the lettering in the window. Rather than taking the map names at face value, we tested on the 40 PSD validation groups (using the polarized glass-trained encoder) whether either region map adds predictive power for locating large input errors beyond elementary polarization cues. Target labels marked the top 20\% of pixels per image by mean absolute RGB difference between input and reference, after clipping errors at the 98th percentile and area-resizing to $128\times128$; this error target is distinct from the polarization-range mask used for PSNR evaluation.

As a baseline, we fitted a regularized logistic regression to five local optical cues: mean intensity, intensity range, degree of linear polarization, and the sine and cosine of twice the polarization angle. We used two-fold cross-validation by group, training on 2,048 sampled pixels per training image and scoring all pixels in held-out groups. We then measured the change in mean area under the receiver operating characteristic curve (AUC) after adding either $m_s$ or $m_r$, using 1,000 paired group resamples for 95\% intervals.

Both maps correlated strongly with raw intensity modulation and degree of polarization, yielding mean Spearman correlations of $-0.67$ and $-0.75$ for $m_s$, and $-0.75$ and $-0.82$ for $m_r$. Adding either map to the five optical features produced negligible gains over the baseline AUC of 0.854: $+0.0016$ (95\% interval $[-0.0001,0.0034]$) for $m_s$ and $+0.0009$ ($[-0.0009,0.0029]$) for $m_r$, with both intervals crossing zero. Thus, even though the restorer relies heavily on the predicted maps, a simple linear classifier gains little additional localization information from them beyond the underlying optical measurements.

\section{Discussion and limitations}
\label{sec:limitations}

\subsection{Reconciling transfer gains with joint-training performance}

The contrast between Experiments 1 and 2 is sharpest on specular highlight removal. At 30k updates per task, polarized joint training lowered highlight-mask PSNR by 0.18~dB relative to Single, whereas freezing a glass-pretrained encoder improved a freshly trained highlight restorer by 5.33~dB over an untrained encoder at the same seed. These two measurements probe different quantities: in Experiment 1, the single-task specialist had 30k updates to optimize its own encoder from scratch, while in Experiment 2, the Init baseline was forced to restore images without adapting the encoder. When both specialists can acquire the necessary features independently, sharing an encoder during joint training leaves little room for further accuracy gains.

One plausible explanation is that intensity modulation across polarizer angles already indicates which regions require restoration, so an encoder trained on either task learns to summarize those variations. Because a specialist accesses polarization measurements from its very first update, cross-task supervision adds little at convergence; transfer becomes apparent only when the target restorer must rely on an encoder trained elsewhere. The narrow gap between Other and Self scores is consistent with this interpretation, though alternative explanations remain viable, including distinct encoder representations that a high-capacity transformer restorer can decode equally effectively.

\subsection{Interpreting optical cues and guidance maps}

Polarized transfer outperformed RGB transfer directly on matched test units at seed 100 despite an identical RGB restoration path. Because switching from RGB to polarization alters channel count, supplies angle-resolved intensities, and appends deterministic Stokes-derived transforms simultaneously (and because PSD's RGB input already averages ten exposures), these results neither isolate a single responsible channel nor generalize directly to single-exposure RGB photography. Differences in scene content, reference construction, and polarizer placement (camera analyzer versus light-source polarizer) further separate the two datasets.

Physical interpretation also depends on the choice of baseline. At seed 100, the frozen glass encoder achieved 24.92~dB on PSD highlights, just 0.13~dB above the five-frame sinusoidal fit in \cref{tab:absolute}. Because the 5.33~dB transfer gain is measured against a frozen untrained encoder, it quantifies what cross-task pretraining recovers relative to random features rather than how far the model surpasses an analytical fit to the same image sequence; targeted comparisons on regions where sinusoidal fitting fails would help separate those effects.

The Experiment 3 interventions qualify how these features are used. Replacing either the guidance maps or the tokens with untrained-encoder outputs degraded the trained restorer, though the two drops are not additive because each substitution shifts the joint feature distribution presented to the backbone (just as map zeroing does). In particular, the global color shift visible after map substitution (\cref{fig:map_swap}) indicates that guidance maps carry image-wide color or intensity information rather than acting solely as local highlight masks. Consistent with that observation, our logistic-regression test found negligible incremental localization value in $m_s$ or $m_r$ over raw optical cues.

Directly testing optical specificity would require varying the source task while holding architecture, input channels, source dataset size, and target training budget fixed, for example comparing another physical separation task (such as diffuse--specular decomposition) against a semantic task (such as object segmentation). Similarly, testing whether spatial alignment of the guidance maps matters could permute map locations while preserving marginal distributions, whereas quantifying the net training benefit of the map pathway requires a map-free baseline trained from scratch.

\subsection{Methodological limitations and scope}

\paragraph{Training stochasticity}
All source encoders were trained at seed 100, and target-seed replication was conducted only for polarized PolaRGB-to-PSD transfer; for every other setting, reported intervals reflect test-unit variability conditional on a single trained checkpoint. In addition, two target runs in the seed-100 PolaRGB-to-PSD comparison were resumed after memory interruptions at 10k steps: model weights, optimizer states, learning-rate schedules, and batch positions were restored, but data-loader worker RNG states could diverge for the remainder of that epoch. Excluding seed 100 and averaging only the two uninterrupted target seeds (101 and 102) gives a mean transfer gain of 6.09~dB. Evaluating multiple independent source seeds remains necessary to capture encoder-level variance.

\paragraph{Evaluation units and test-set reuse}
The PolaRGB test set comprises only eight scenes, meaning a single scene can shift mean PSNR substantially, and the 11 validation folders share six reference images; treating individual frames as independent observations would therefore understate uncertainty. In addition, the registered contrasts, follow-up transfer runs, and qualitative selections draw on overlapping test data, so confirming transfer on unseen scenes remains important. All guidance-map interventions were restricted to validation data.

\paragraph{Training horizons}
All findings apply strictly to the evaluated budgets. We did not train a 120k RGB joint model. In RGB transfer to PolaRGB, validation PSNR rose between 15k and 20k target updates by 0.43~dB for Other and 0.60~dB for Init, both above the protocol's 0.3~dB threshold for considering schedule extensions; we kept the uniform 20k horizon across all transfer arms, so the inconclusive RGB glass-transfer estimate may reflect incomplete convergence rather than an asymptotic limit.

\section{Conclusion}
\label{sec:conclusion}

Encoders trained on polarization measurements learn representations that transfer across glass reflection removal and specular highlight removal. When a glass-pretrained encoder is frozen and paired with a newly trained highlight restorer, highlight-mask PSNR improves by 5.84~dB on average over an untrained encoder across three target seeds. Transfer in the opposite direction raises full-image glass PSNR by 2.14~dB across eight scenes at the single seed evaluated, and both gains exceed their RGB counterparts at the common seed.

By contrast, joint training offers storage savings rather than reliable accuracy improvements. Sharing one model halves total stored parameters across the two tasks; once total updates are matched, RGB joint training differs from single-task specialists by only $-0.15$~dB on glass and $+0.07$~dB on highlights, while doubling the polarized joint schedule improves highlights without an established gain on glass. Guidance-map interventions confirm that both joint and single-task restorers rely on the encoder's spatial maps from early checkpoints onward, with dependence increasing more steeply under single-task training. Determining which specific physical cues underlie the observed transfer remains a question for controlled multi-source experiments.


\section*{CRediT authorship contribution statement}
\textbf{Naoto Nishida:} Conceptualization, Methodology, Software, Validation, Formal analysis, Investigation, Data curation, Writing -- original draft, Writing -- review \& editing, Visualization, Project administration.

\section*{Declaration of competing interest}
The author declares no known competing financial interests or
personal relationships that could have appeared to influence the work reported
in this paper.

\section*{Funding}
This research did not receive any specific grant from funding agencies in the public, commercial, or not-for-profit sectors.

\section*{Data availability}
\textbf{Code and data availability.} PSD and PolaRGB are publicly available from their original providers (\cref{sec:4_1}). Upon acceptance, we will release the training, evaluation and statistical-analysis code, the environment specification, all configurations, the lists of training, validation and test groups, the trained checkpoints with their model and schedule identifiers, the per-unit evaluation results behind every table, the scripts that regenerate every table and figure from those results, and the dated pre-registration document with its amendment log. The code will be hosted on GitHub, and the complete release will be archived on Zenodo with a version-specific DOI. The final manuscript will give both links.

\section*{Declaration of generative AI and AI-assisted technologies in the manuscript preparation process}
The author used Claude (Anthropic) and Codex (OpenAI) to help write experiment scripts and used Codex to assist with manuscript drafting, editing and figure preparation. The author takes full responsibility for the content of the article.

\bibliographystyle{elsarticle-num}
\bibliography{references}

\end{document}